\documentclass[11pt]{article}
\usepackage[preprint]{acl}
\usepackage{times}
\usepackage{latexsym}
\usepackage[T1]{fontenc}
\usepackage[utf8]{inputenc}
\usepackage{microtype}
\usepackage{amsmath,amssymb}
\usepackage{booktabs}
\usepackage{tabularx}
\usepackage{tikz}
\usetikzlibrary{arrows.meta}

\title{SDVD Fine-Tuning with One Trainable Scale per Singular Value}
\author{Zijiang YANG \\ University of Texas at Austin \\ \texttt{zy4957@eid.utexas.edu}}
\hypersetup{pdftitle={SDVD Fine-Tuning with One Trainable Scale per Singular Value},
  pdfauthor={Zijiang YANG},
  pdfsubject={ACL manuscript on parameter-efficient fine-tuning}}
\newcommand{\ia}{$(\mathrm{IA})^3$}
\newcommand{\diag}{\operatorname{diag}}

\begin{document}
\maketitle

\begin{abstract}
An adapter with a small trainable budget must allocate its parameters to update directions that matter for the task. We introduce Singular Diagonal Value Decomposition (SDVD), which adapts a frozen projection as \(U\diag(\ell)\Sigma V^\top\) with one trainable scale per singular value. A centered residual preserves the pretrained function at initialization, and task checkpoints contain only the scale vectors. We evaluate SDVD in single-task and shared multi-task settings on Qwen3 and Llama backbones up to 8B parameters. Across these backbones, SDVD trains fewer than \(0.015\%\) of the base parameters. On Llama 3.2 1B, SDVD uses \(5\%\) of rank-four LoRA's trainable parameters and achieves similar scores on task-specific TabFact and shared multi-task HiTab. On Qwen3-0.6B WikiSQL, SDVD improves exact match over three equal-budget alternatives across three seeds. With more training data, it ties \ia{} on exact match with \(40\%\) fewer trainable parameters. The results identify tasks on which tuning one scale per singular direction achieves comparable performance with substantially fewer trainable parameters.
\end{abstract}

\section{Introduction}
Parameter-efficient fine-tuning adapts a frozen model with a small set of trainable parameters. The number of learned coefficients and the directions they control jointly determine which updates an adapter can express. LoRA learns two factors and trains \(r(m+n)\) values for a rank-\(r\) update to an \(m\)-by-\(n\) projection \citep{lora}. \ia{} uses trainable vectors to rescale activations in their native coordinates \citep{ia3}. The singular vectors of a pretrained projection provide paired input and output directions determined by its weights. We study whether scaling these directions with one vector per projection can retain the performance of larger adapters.

Singular Diagonal Value Decomposition (SDVD) parameterizes a frozen projection \(W=U\Sigma V^\top\) as \(\widetilde W=U\diag(\ell)\Sigma V^\top\). Only the \(d=\min(m,n)\) entries of \(\ell\) are trainable. This parameterization preserves the pretrained projection at unit initialization and allows each nonzero singular component to be adjusted independently.

Across task-specific and shared multi-task evaluations, SDVD achieves performance comparable to larger adapters on several benchmarks. On Llama 3.2 1B, it scores close to rank-four LoRA on task-specific TabFact and shared HiTab with \(95\%\) fewer trainable parameters. On SQuAD with Qwen3-1.7B, SDVD comes within one percentage point of \ia{} with half as many trainable parameters. Larger adapters lead in several \mbox{WikiSQL} settings.

\paragraph{Motivation.} We ask whether scaling pretrained singular directions with one trainable vector per projection can retain the performance of larger adapters.

\paragraph{Findings.} SDVD trains fewer than \(0.015\%\) of each tested backbone's parameters and achieves comparable scores to larger adapters on several benchmarks. On Qwen3-0.6B \mbox{WikiSQL}, it outperforms all three equal-budget controls in exact match across three seeds.

\paragraph{Contributions.} We (1)~derive a centered residual and a rule for merging it into the pretrained weight; (2)~characterize the update rank and derive gradients for the learned scales; (3)~measure parameter efficiency for task-specific and shared adapters; (4)~assess basis choice with equal-budget controls and spectral-band ablations; and (5)~diagnose WikiSQL execution gains over QDR through paired predictions.

\section{Related work}
\paragraph{Activation scaling and low-rank updates.}
\ia{} learns vectors that rescale attention and feed-forward activations in their native coordinates \citep{ia3}. LoRA factorizes the weight update into two trainable low-rank factors \citep{lora}. LoRA-FA freezes the input factor and learns the output factor \citep{lorafa}. This design motivates our rank-one fixed-A control, which trains \(m\) output coefficients on a wide \(m\)-by-\(n\) projection and matches SDVD's parameter budget.

\paragraph{Spectral and QR adaptation.}
FSGAN adapts singular values in GANs, and SVDiff learns singular-value offsets in diffusion models \citep{fsgan,svdiff}. Plain SVFT learns additive diagonal coefficients in a frozen singular basis. Other SVFT variants allow off-diagonal terms \citep{svft}. SDVD gives the same updates as plain SVFT for nonzero singular values via \(\delta_i=\sigma_i(\ell_i-1)\). This parameterization weights the scale gradient by \(\sigma_i\). SVFit trains the leading singular values while freezing the rest \citep{svfit}. Our band study tests leading, trailing, and spread selections at equal budget. QDR rescales an unpivoted QR basis. QR-LoRA uses a truncated, pivoted QR basis, and OLoRA uses QR to initialize low-rank factors \citep{qrloRA,olora}.

\section{SDVD}
\subsection{Multiplicative scaling}
\begin{figure*}[t]
\centering
\begin{tikzpicture}[
  x=1pt,y=1pt,
  flow/.style={-{Stealth[length=3.8pt,width=3.9pt]}, draw=black!62, line width=0.55pt},
  box/.style={draw=black!35, fill=black!3, rounded corners=2pt,
    line width=0.5pt, align=center, font=\small, inner xsep=4pt, inner ysep=2.6pt},
  learned/.style={box, draw=teal!75!black, fill=teal!8},
  panel/.style={anchor=west, font=\small\bfseries, inner sep=0pt},
  note/.style={font=\scriptsize, text=black!75, inner sep=0pt},
]
\path[use as bounding box] (0,10) rectangle (392,93);
\draw[black!20, line width=0.45pt] (183,11) -- (183,92);

\node[panel] at (4,86) {(a) Construct the adapter};
\node[box, minimum width=26pt] (weight) at (17,60) {\(W\)};
\node[box, minimum width=54pt] (factors) at (82,60) {\(U\Sigma V^\top\)};
\node[learned, minimum width=50pt] (scale) at (145,60)
  {\(\ell\gets\mathbf{1}_d\)\\[-1pt]{\scriptsize Trainable}};
\node[box, minimum width=168pt] (adapted) at (89,23)
  {\(\widetilde W=U\diag(\ell\odot\sigma)V^\top\)};
\draw[flow] (weight) -- node[note, above=3pt] {SVD} (factors);
\draw[flow] (factors.south) -- (factors.south |- adapted.north);
\draw[flow] (scale.south) -- (scale.south |- adapted.north);

\node[panel] at (195,86) {(b) Apply the centered update};
\node[font=\small, inner sep=1pt] (input) at (198,60) {\(x\)};
\node[box, minimum width=44pt] (linear) at (238,60) {\(z=Wx\)};
\node[box, minimum width=38pt] (base) at (302,60) {\(z+b\)};
\node[circle, draw=black!48, line width=0.55pt, minimum size=13pt,
  inner sep=0pt, font=\small] (add) at (355,60) {\(+\)};
\node[font=\small, inner sep=1pt] (output) at (382,60) {\(y\)};
\node[box, minimum width=132pt] (residual) at (268,23)
  {\(U[(\ell-\mathbf{1})\odot(U^\top z)]\)};
\draw[flow] (input) -- (linear);
\draw[flow] (linear) -- (base);
\draw[flow] (base) -- (add);
\draw[flow] (add) -- (output);
\draw[flow] (linear.south) -- (linear.south |- residual.north);
\draw[flow] (residual.east) -| (add.south);
\end{tikzpicture}
\caption{\textbf{SDVD construction and forward pass.} Each trainable scale \(\ell_i\) reweights a frozen singular value \(\sigma_i\). Initializing \(\ell=\mathbf{1}_d\) makes the correction zero and preserves \(Wx+b\).}
\label{fig:sdvd-construction}
\end{figure*}
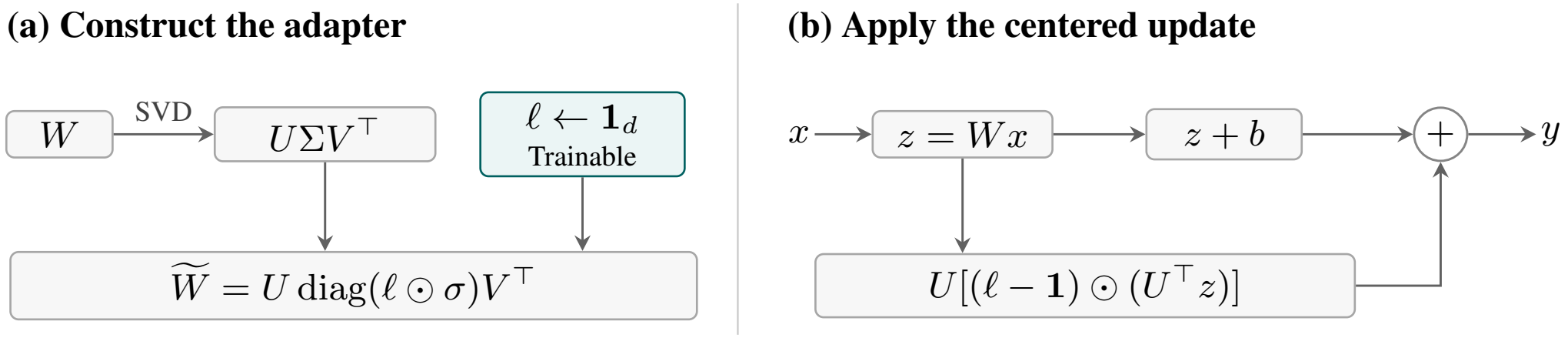

Let \(W\in\mathbb R^{m\times n}\) be a frozen projection with bias \(b\), and let \(d=\min(m,n)\). Write its reduced singular value decomposition as \(W=U\Sigma V^\top\), with orthonormal columns in \(U\) and \(V\) and \(\Sigma=\diag(\sigma)\). SDVD learns unconstrained scales \(\ell\in\mathbb R^d\) initialized to \(\mathbf{1}\). Figure~\ref{fig:sdvd-construction} shows the construction and forward pass. Its output and weight update are
\begin{align}
 y &= U\diag(\ell)\Sigma V^\top x+b, \label{eq:map}\\
 \Delta W &= \sum_{i=1}^d (\ell_i-1)\sigma_i u_i v_i^\top. \label{eq:delta}
\end{align}
The matrices \(u_i v_i^\top\) are orthonormal under the Frobenius inner product. The rank of \(\Delta W\) equals the number of nonzero coefficients \((\ell_i-1)\sigma_i\), so the update can have rank \(d\) with only \(d\) learned values when \(W\) has full rank. For each nonzero \(\sigma_i\), SDVD can attain the same coefficient as additive diagonal scaling. Multiplicative parameterization weights the scale gradient by \(\sigma_i\) and keeps zero singular values fixed. For a scalar loss with output gradient \(g\), the derivative with respect to \(\ell_i\) is \(\sigma_i(u_i^\top g)(v_i^\top x)\).

\subsection{Centered residual}
Using \(U^\top W=\Sigma V^\top\), we express Equation~\ref{eq:map} through the frozen layer and a residual.
\begin{equation}
\begin{aligned}
 z &= Wx,\\
 y &= z+b+U[(\ell-\mathbf{1})\odot (U^\top z)].
\end{aligned}
\label{eq:residual}
\end{equation}
The residual vanishes at initialization. The unmerged adapter stores \(U\) and the scale vector alongside the frozen projection. For the wide projections tested here, we obtain the ordered left singular vectors from the symmetric eigendecomposition of \(WW^\top\) in float64. The basis is stored in bfloat16 and the scales train in float32. The unmerged implementation adds \(md\) frozen values and two matrix products totaling \(2md\) multiply-accumulates per token. The update can be folded into \(W\) for deployment. We time the unmerged implementation.

In exact arithmetic the residual can be evaluated as a single merged projection with weight
\begin{equation}
\widetilde W = W + U\diag(\ell-\mathbf{1})U^\top W.
\label{eq:merge}
\end{equation}
Merging retains the bias and can change rounding in bfloat16. Across target layers, full SDVD trains \(\sum_j d_j\) values and stores \(\sum_j m_jd_j\) frozen basis entries at runtime. Reloading the scales requires the same pretrained weights and ordered basis, including the choice of basis within degenerate subspaces.

\subsection{Matched comparisons}
QDR writes \(W=QR\) and learns \(Q\diag(\ell)R\). It uses Equation~\ref{eq:residual} with \(Q\) in place of \(U\) because \(R=Q^\top W\). For each wide weight, the leading square panel determines the QR basis, which is computed in float32 and stored in bfloat16. QDR and SDVD train the same number of scalars and store equally sized bases. Their update directions differ, since QDR scales \(q_i r_i^\top\) and SDVD scales \(\sigma_i u_i v_i^\top\).

All adapters in the main comparisons target key, value, and feed-forward down projections. \ia{} learns \(m\) output scales for key and value projections and \(n\) input scales for down projections. The frozen base uses the same evaluation items and prompts. Supplementary Section~S4 reports the earlier low-rank LoRA comparisons \citep{lora} on the same target projections.

\section{Experimental design}
\label{sec:experiment}
We first train task-specific adapters and then compare equal-budget controls on larger holdouts and adapters shared across tasks. Appendix~\ref{app:reproduction} lists the settings and prompts.
\paragraph{Structured tasks.} Qwen3-0.6B and Qwen3-1.7B \citep{qwen} cover TabFact \citep{tabfact}, HiTab \citep{hitab}, FinQA \citep{finqa}, and WikiSQL \citep{wikisql}. Llama 3.2 1B and 3B Instruct \citep{llama32} cover TabFact and WikiSQL. Each adapter trains on 512 examples and is evaluated on 200 held-out examples from the same task. Within each setting, all methods use identical train and evaluation items. We use training seed 42 and evaluation seed 20260721. On Qwen3-0.6B we also test training seeds 43 and 44 on TabFact and WikiSQL with the same held-out items. The WikiSQL repeats follow the largest initial SDVD gain. We report binary accuracy for TabFact, normalized answer exact match for HiTab, numeric answer match for FinQA, and normalized SQL string exact match for WikiSQL. The TabFact sampling pool contains 7,520 items drawn from the normalized archive.

\paragraph{Task-trained capabilities.} We fit a separate Qwen3-1.7B adapter for each task with final-answer supervision. MMLU Elementary Mathematics \citep{mmlu} uses five development and 41 validation items for ten epochs (60 optimizer steps) and held-out test items. ARC-Challenge \citep{arc}, GSM8K \citep{gsm}, SQuAD v1.1 \citep{squad}, and MultiNLI \citep{mnli} each use 512 training examples for one epoch (64 steps). Evaluation uses the test splits of ARC-Challenge and GSM8K, the SQuAD validation split, and the MultiNLI matched validation split. We deduplicate training inputs and exclude exact matches to held-out inputs. Each evaluation uses 200 items.

MMLU, ARC-Challenge, and MultiNLI use forced-choice accuracy based on answer likelihood. SQuAD uses case-folded word-token exact match. GSM8K uses numeric accuracy under two greedy decoding protocols. Concise mode caps generation at 32 tokens, and Thinking Mode uses 1,000 tokens. Both modes evaluate the same questions and task-trained checkpoints.

\paragraph{Training and hardware.} We use AdamW with peak learning rate \(2\times10^{-4}\), cosine decay, approximately \(5\%\) warmup, weight decay 0.01, and gradient clipping at norm 1. Training uses native chat templates and supervises the answer and end-of-sequence token. The 512-token input budget includes supervised answers during training. At evaluation, generation caps apply separately. The effective batch size is eight. Appendix~\ref{app:reproduction} gives the microbatch, gradient accumulation, and evaluation settings for each run. The initial grid and capability study use a single RTX 3080 Ti, PyTorch 2.5.1, CUDA 12.1, and Transformers 4.51.3. Training-loop times exclude preprocessing, model loading, adapter setup, and evaluation.

\section{Results}
\subsection{Structured tasks}
On Llama 3.2 1B TabFact, 49,152 SDVD scales reach 52.5\% accuracy, compared with 49.0\% for the base and 50.5\% for \ia{} with three times as many parameters. Rank-1 LoRA uses five times as many and reaches 52.0\%, one item behind SDVD (Table~\ref{tab:sdvd-main} and Supplementary Table~S8). On the same backbone's WikiSQL task, rank-1 LoRA reaches 55.0\% and \ia{} reaches 48.5\%, compared with 39.5\% for SDVD. The TabFact rankings change across training seeds on Qwen3-0.6B.

\begin{table}[ht!]
\centering\small
\setlength{\tabcolsep}{4pt}
\begin{tabular}{lrrrr}
\toprule
Benchmark & Base & \ia{} & QDR & SDVD \\
\midrule
\textit{Qwen3-1.7B} & \textit{0} & \textit{0.0133} & \textit{0.0067} & \textit{0.0067} \\
TabFact & 60.5 & \textbf{65.0} & 62.0 & 62.5 \\
HiTab & 40.0 & 42.0 & \textbf{42.5} & 41.5 \\
FinQA & \textbf{2.0} & \textbf{2.0} & \textbf{2.0} & \textbf{2.0} \\
WikiSQL & 21.0 & \textbf{42.5} & \textbf{42.5} & 41.0 \\
\addlinespace
\textit{Qwen3-0.6B} & \textit{0} & \textit{0.0241} & \textit{0.0144} & \textit{0.0144} \\
TabFact & \textbf{57.5} & 54.5 & 56.5 & 57.0 \\
HiTab & 25.5 & \textbf{33.5} & 32.5 & 33.0 \\
FinQA & \textbf{1.0} & \textbf{1.0} & \textbf{1.0} & \textbf{1.0} \\
WikiSQL & 2.5 & \textbf{27.0} & 17.0 & 25.0 \\
\addlinespace
\textit{Llama 3.2 1B} & \textit{0} & \textit{0.0119} & \textit{0.0040} & \textit{0.0040} \\
TabFact & 49.0 & 50.5 & 52.0 & \textbf{52.5} \\
WikiSQL & 31.0 & \textbf{48.5} & 39.5 & 39.5 \\
\addlinespace
\textit{Llama 3.2 3B} & \textit{0} & \textit{0.0089} & \textit{0.0045} & \textit{0.0045} \\
TabFact & 57.5 & \textbf{58.5} & 57.5 & 56.5 \\
WikiSQL & 51.0 & \textbf{66.5} & 61.0 & 63.5 \\
\bottomrule
\end{tabular}
\caption{Structured-task scores (\%) at seed 42 with 512 training and 200 held-out items per task. Italic rows give trainable shares (\% of the frozen base).}
\label{tab:sdvd-main}
\end{table}

\begin{table}[ht!]
\centering\small
\setlength{\tabcolsep}{4pt}
\begin{tabular}{lrrrrr}
\toprule
Benchmark & Seed & \ia{} & QDR & SDVD & $\Delta$ \\
\multicolumn{2}{l}{\textit{Trainable (\% of base)}} & 0.0241 & 0.0144 & 0.0144 &  \\
\midrule
TabFact & 42 & 54.5 & 56.5 & \textbf{57.0} & $+0.5$ \\
 & 43 & \textbf{59.0} & 58.0 & 57.5 & $-0.5$ \\
 & 44 & 56.5 & \textbf{57.5} & 56.5 & $-1.0$ \\
WikiSQL & 42 & \textbf{27.0} & 17.0 & 25.0 & $+8.0$ \\
 & 43 & \textbf{27.5} & 15.5 & 23.0 & $+7.5$ \\
 & 44 & \textbf{26.5} & 16.5 & 21.0 & $+4.5$ \\
\bottomrule
\end{tabular}
\caption{Qwen3-0.6B scores (\%) on the same 200 items per task. $\Delta$ is SDVD minus QDR in points. Base scores are 57.5\% on TabFact and 2.5\% on WikiSQL.}
\label{tab:sdvd-seeds}
\end{table}

\paragraph{WikiSQL seed repeats.} On Qwen3-0.6B, SDVD outperforms QDR by 8.0, 7.5, and 4.5 percentage points at seeds 42, 43, and 44 with 86,016 trainable scales each (Table~\ref{tab:sdvd-seeds}). At seed 42, SDVD corrects 17 QDR errors and loses one QDR success. The same held-out set gives net gains of 15 and nine correct items at the two later seeds. \ia{} leads both basis adapters on all three runs with 143,360 trainable scales.

Elsewhere on WikiSQL, SDVD gains 2.5 points over QDR on Llama 3.2 3B, ties on 1B, and loses 1.5 points on Qwen3-1.7B. FinQA scores remain at or below 2.0\% on both Qwen3 models.

\subsection{Task-trained capabilities}
\begin{table}[ht!]
\centering\small
\setlength{\tabcolsep}{3pt}
\begin{tabular}{lrrrr}
\toprule
Benchmark & Base & \ia{} & QDR & SDVD \\
\textit{Trainable (\% of base)} & 0 & 0.0133 & 0.0067 & 0.0067 \\
\midrule
MMLU Elem. Math & 52.0 & \textbf{53.5} & \textbf{53.5} & 52.5 \\
ARC-Challenge & \textbf{78.5} & 76.5 & 76.5 & 76.5 \\
GSM8K (concise) & 3.0 & 13.0 & \textbf{13.5} & \textbf{13.5} \\
GSM8K (Thinking Mode) & 78.5 & 77.0 & 75.0 & \textbf{80.0} \\
SQuAD v1.1 & 18.0 & \textbf{67.5} & 66.5 & 66.5 \\
MultiNLI matched & 70.5 & \textbf{72.5} & \textbf{72.5} & 71.5 \\
\bottomrule
\end{tabular}
\caption{Qwen3-1.7B scores (\%) on 200 matched items per task. Trainable counts are in Table~\ref{tab:sdvd-setup}. Both GSM8K rows use the same questions and checkpoints.}
\label{tab:supervised}
\end{table}

\paragraph{Forced choice.} SDVD trails QDR and \ia{} by one point on MMLU Elementary Mathematics and matched MultiNLI (Table~\ref{tab:supervised}). The frozen base leads all three adapters by two points on ARC-Challenge.

\paragraph{SQuAD.} SDVD and QDR correctly answer the same 133 items, raising exact match from 18.0\% to 66.5\%. \ia{} scores 67.5\%. Among the 97 questions that both adapters answer correctly and the base misses, 90 frozen-model responses already contain a reference span after normalization. This pattern is consistent with improved answer formatting.

\paragraph{GSM8K.} Under concise decoding, an extractable number appears in 11.0\% of frozen-model responses, 98.5\% of \ia{} responses, and 98.0\% of QDR and SDVD responses. In Thinking Mode, SDVD scores 80.0\%, versus 75.0\% for QDR and 78.5\% for the frozen model. SDVD corrects 15 QDR errors and loses five QDR successes. Nine of the ten net gains come from questions where only one of the adapters produces an extractable number. This single training seed shows higher scored accuracy for SDVD under the specified generation and extraction protocol.

\subsection{Fresh holdouts and equal budgets}
\label{sec:followup}
\paragraph{Protocol.} We compare adapters on 1,024 new TabFact items and 1,024 new WikiSQL items from the same held-out splits. Sampling excludes the original 200 items by row and ID. For each model, task, and seed, the adapters use identical training examples, target projections, prompts, and scoring. Qwen3-0.6B uses seeds 42, 43, and 44. Llama 3.2 3B and Qwen3-8B use seed 42. Per task, Qwen3-0.6B and Llama use 512 training examples and an effective batch size of eight. Qwen3-8B uses 1,024 examples and an effective batch size of 16. Each setting uses 64 optimizer steps, the learning rate and context budget from Section~\ref{sec:experiment}, and bfloat16 on a single 48~GiB NVIDIA vGPU.

\paragraph{Equal-budget controls.} SDVD, QDR, native output scaling, and fixed-A rank-1 LoRA each train \(m\) values per wide \(m\)-by-\(n\) projection. Output scaling multiplies the coordinates of \(Wx\), which is equivalent to basis scaling with the identity basis for the bias-free projections. Fixed-A LoRA replaces \(W\) with \(W+v a^\top\), where \(a\in\mathbb{R}^{n}\) is a frozen random input direction and \(v\in\mathbb{R}^{m}\) starts at zero and trains. This follows the frozen-factor design of \citet{lorafa}. We also train \ia{} and ordinary rank-1 LoRA, which have larger parameter budgets (Supplementary Table~S2). LoRA initialization is shared across training seeds.

\paragraph{Spectral bands.} On Qwen3-0.6B, we apply SDVD to the largest quarter, smallest quarter, or an evenly spaced quarter of the singular values in each projection. At each setting we train 21,504 scales, compared with 86,016 for all directions. The remaining scales are fixed at one. The decomposition procedure and optimizer settings are the same across bands.

\paragraph{WikiSQL execution.} We parse generated SQL with a restricted single-table SELECT grammar and execute it on the official read-only test database \citep{wikisql}. We compare ordered result rows against those of the official structured query and score unexecutable outputs as errors. Parsing the normalized reference strings reproduces the structured-query result on 1,016 of the 1,024 items.

\begin{table*}[t]
\centering\small
\setlength{\tabcolsep}{4pt}
\begin{tabular}{llrrrrrrr}
\toprule
Backbone & Seed & Base & \ia{} & QDR & Output & Fixed-A & LoRA-1 & SDVD \\
\midrule
\multicolumn{9}{l}{\textit{Trainable parameters (\% of base)}} \\
Qwen3-0.6B &  & 0 & 0.0241 & 0.0144 & 0.0144 & 0.0144 & 0.0385 & 0.0144 \\
Llama 3.2 3B &  & 0 & 0.0089 & 0.0045 & 0.0045 & 0.0045 & 0.0170 & 0.0045 \\
Qwen3-8B &  & 0 & 0.0063 & 0.0027 & 0.0027 & 0.0027 & 0.0117 & 0.0027 \\
\midrule
\multicolumn{9}{l}{\textit{TabFact accuracy}} \\
Qwen3-0.6B & 42 & 55.4 & 56.9 & 56.5 & \textbf{56.7} & 56.5 & 51.7 & 56.2 \\
 & 43 & 55.4 & 56.8 & \textbf{57.6} & 57.2 & \textbf{57.6} & 57.0 & 57.1 \\
 & 44 & 55.4 & 56.4 & 56.5 & 56.1 & \textbf{56.8} & 51.6 & \textbf{56.8} \\
Llama 3.2 3B & 42 & 57.2 & 59.2 & 58.7 & \textbf{59.1} & 58.5 & 58.3 & 59.0 \\
Qwen3-8B & 42 & 70.2 & 67.7 & 67.9 & 68.0 & \textbf{70.1} & 67.2 & 67.8 \\
\midrule
\multicolumn{9}{l}{\textit{WikiSQL normalized SQL exact match}} \\
Qwen3-0.6B & 42 & 3.4 & 29.4 & 23.7 & 25.0 & 22.1 & 43.7 & \textbf{27.9} \\
 & 43 & 3.4 & 28.5 & 23.1 & 24.6 & 20.8 & 42.4 & \textbf{26.8} \\
 & 44 & 3.4 & 29.6 & 23.1 & 24.6 & 22.1 & 42.9 & \textbf{26.7} \\
Llama 3.2 3B & 42 & 46.0 & 64.8 & 60.2 & \textbf{63.2} & 53.3 & 71.3 & 63.1 \\
Qwen3-8B & 42 & 50.0 & 48.9 & 46.8 & 45.8 & \textbf{48.2} & 58.6 & 47.1 \\
\bottomrule
\end{tabular}
\caption{Fresh held-out scores (\%) on 1,024 new items per task. Output is native output scaling. Both LoRA variants use rank one. Bold marks row maxima among QDR, Output, Fixed-A, and SDVD at equal budgets.}
\label{tab:fresh-main}
\end{table*}

\begin{table}[ht!]
\centering\small
\setlength{\tabcolsep}{4pt}
\begin{tabular}{lrrrrr}
\toprule
Task & Seed & All & Largest & Smallest & Spread \\
\midrule
TabFact & 42 & \textbf{56.2} & 55.8 & 55.1 & 55.8 \\
 & 43 & \textbf{57.1} & 56.2 & 54.9 & 55.1 \\
WikiSQL & 42 & \textbf{27.9} & 10.1 & 5.1 & 6.8 \\
 & 43 & \textbf{26.8} & 10.2 & 4.3 & 6.6 \\
\bottomrule
\end{tabular}
\caption{Qwen3-0.6B scores (\%) on 1,024 items per task. All directions train 86,016 scales (0.0144\% of base) and each quarter trains 21,504 (0.0036\%).}
\label{tab:fresh-bands}
\end{table}

\begin{table}[ht!]
\centering\small
\setlength{\tabcolsep}{4pt}
\begin{tabular}{rrrr}
\toprule
Train examples & \ia{} & QDR & SDVD \\
\textit{Trainable (\% of base)} & 0.0241 & 0.0144 & 0.0144 \\
\midrule
512 & \textbf{29.4} & 23.7 & 27.9 \\
2,048 & \textbf{44.0} & 42.8 & \textbf{44.0} \\
\bottomrule
\end{tabular}
\caption{Qwen3-0.6B WikiSQL exact match (\%) at seed 42. The 2,048 examples include the original 512.}
\label{tab:fresh-data}
\end{table}

\paragraph{Fresh WikiSQL results.} Across the three Qwen3-0.6B seeds, SDVD reaches 26.66--27.93\% normalized SQL exact match. It leads QDR by 3.52--4.20 points, native output scaling by 2.05--2.93, and fixed-A rank-1 LoRA by 4.59--5.96, with 86,016 trainable parameters in each comparison (Tables~\ref{tab:fresh-main} and~\ref{tab:paired-wikisql-em}). Ordinary rank-1 LoRA reaches 42.38--43.65\% with 229,376 parameters. \ia{} also scores higher at all three seeds with 143,360. On Qwen3-0.6B TabFact, the four equal-budget adapters stay within 0.8 points of one another at each seed.

\paragraph{Which singular values to scale.} For WikiSQL the largest quarter leads the smallest and the spread quarters at the same 21,504-scale budget on both seeds (Table~\ref{tab:fresh-bands}). It reaches 10.06\% and 10.16\% exact match, compared with 27.93\% and 26.76\% when training all directions. The largest quarter improves on the 3.42\% frozen score while giving up much of the full adapter's gain. It reduces the frozen basis from 168 to 42 MiB and the seed-42 training loop from 11.43 to 10.25 seconds. On TabFact the smaller differences make the effect of band selection task-dependent.

\paragraph{Execution and output validity.} On Qwen3-0.6B, SDVD leads QDR by 5.08, 5.18, and 4.30 points under WikiSQL execution scoring (Supplementary Table~S3 and Table~\ref{tab:paired-wikisql-exec}). These are net gains of 52, 53, and 44 correct outputs. On items where both completions could be executed, the net differences are $-1$, $+2$, and $-2$ answers. The gains are concentrated on outputs that are executable from only one adapter under this parser.

\paragraph{Training-set and step-count extension.} We expand the seed-42 Qwen3-0.6B WikiSQL training sample from 512 to 2,048 items, retaining all 512 original items and increasing the optimizer steps from 64 to 256. SDVD and \ia{} both reach 44.04\% exact match with 86,016 and 143,360 trainable values, respectively. QDR reaches 42.77\% (Table~\ref{tab:fresh-data}). Under execution scoring, the three adapted scores are 60.25\% for SDVD, 60.94\% for \ia{}, and 57.42\% for QDR. The SDVD--QDR exact-match gap falls from 4.20 to 1.27 points under the larger training recipe.

\paragraph{Llama 3.2 3B.} On WikiSQL, SDVD trains 143,360 scales and reaches 63.09\%, up from 46.00\% for the frozen base. Native output scaling reaches 63.18\% with the same budget, a one-item difference. \ia{} reaches 64.84\% with 286,720 trainable values, and rank-1 LoRA reaches 71.29\% with 544,768. The gains over QDR persist under execution scoring, and native output scaling stays close.

\paragraph{Qwen3-8B.} SDVD trains 221,184 scales, or 0.0027\% of the 8.19B-parameter base model. It scores 67.77\% on TabFact versus 70.21\% for the frozen model (Table~\ref{tab:fresh-main}). On WikiSQL, SDVD moves exact match from 50.00\% to 47.07\% while execution accuracy increases from 62.89\% to 64.55\%. The paired item-bootstrap 95\% interval for the execution gain over the base is $-0.78$ to $+4.10$ percentage points. QDR gets three fewer exact matches and three more correct executions than SDVD. At the same parameter count, fixed-A LoRA reaches 70.12\% on TabFact and 48.24\% WikiSQL exact match, with 58.79\% execution accuracy. On WikiSQL, ordinary rank-1 LoRA trains 958,464 values and reaches 58.59\% exact match and 80.47\% execution accuracy. Device-wide telemetry peaks at 48,325 of 49,140 MiB during the 8B campaign.

\subsection{Shared and task-specific adapters}
\label{sec:multitask}
We compare one shared adapter with four independently trained adapters on TabFact, WikiSQL, HiTab, and FinQA. For each backbone, method, and seed, each task supplies the same 512 training examples to both regimes. A shared adapter sees all 2,048 training examples and is evaluated unchanged on each task. The separate arm uses the adapter trained for the evaluated task. Qwen3-0.6B uses training seeds 42 and 43, and Llama 3.2 1B uses seed 42. Each task uses 512 held-out items disjoint from the original 200. The TabFact and WikiSQL sets are subsets of the 1,024-item holdouts in Section~\ref{sec:followup}. Prompts and target projections are matched across regimes.

Each shared update uses eight examples per task. We normalize the loss within each task by its number of supervised tokens, average the four losses, and apply one optimizer update. A separate adapter uses eight examples per update and the loss for its own task. Both regimes make 64 optimizer updates per adapter with a peak learning rate of \(2\times10^{-4}\), one epoch, and the same AdamW and scheduling settings as Section~\ref{sec:experiment}. The collection of four separate checkpoints holds four times as many learned values as one shared checkpoint. The backbone and any frozen basis can be reused across the separate checkpoints.

Methods use bfloat16 on a single 48~GiB NVIDIA vGPU. We report TabFact accuracy, HiTab normalized exact match, FinQA numeric accuracy, and WikiSQL normalized SQL exact match separately. WikiSQL is also scored by executing parseable queries against the official test database with the protocol from Section~\ref{sec:followup}.

\begin{table*}[t!]
\centering\small
\setlength{\tabcolsep}{5pt}
\begin{tabular}{lrrrrrrrrr}
\toprule
& & \multicolumn{2}{c}{\ia{}} & \multicolumn{2}{c}{QDR} & \multicolumn{2}{c}{SDVD} & \multicolumn{2}{c}{SDVD / \ia{} (\%)} \\
\cmidrule(lr){3-4}\cmidrule(lr){5-6}\cmidrule(lr){7-8}\cmidrule(lr){9-10}
Benchmark & Base & Separate & Shared & Separate & Shared & Separate & Shared & Separate & Shared \\
\midrule
\textit{Qwen3-0.6B, seed 42} & \textit{0} & \multicolumn{2}{c}{\textit{0.0241}} & \multicolumn{2}{c}{\textit{0.0144}} & \multicolumn{2}{c}{\textit{0.0144}} & & \\
TabFact accuracy & 55.86 & \textbf{58.79} & 58.20 & 58.01 & 57.81 & 57.42 & 57.23 & 97.7 & 98.3 \\
WikiSQL exact match & 3.71 & \textbf{29.69} & 11.72 & 22.66 & 8.59 & 27.73 & 8.79 & 93.4 & 75.0 \\
WikiSQL execution & 4.69 & \textbf{40.62} & 15.82 & 30.86 & 12.11 & 37.50 & 11.91 & 92.3 & 75.3 \\
HiTab exact match & 19.73 & 23.83 & 23.83 & \textbf{24.02} & 23.44 & 23.24 & 23.63 & 97.5 & 99.2 \\
FinQA numeric accuracy & 1.17 & \textbf{1.37} & \textbf{1.37} & \textbf{1.37} & \textbf{1.37} & \textbf{1.37} & \textbf{1.37} & 100.0 & 100.0 \\
\addlinespace
\textit{Qwen3-0.6B, seed 43} & \textit{0} & \multicolumn{2}{c}{\textit{0.0241}} & \multicolumn{2}{c}{\textit{0.0144}} & \multicolumn{2}{c}{\textit{0.0144}} & & \\
TabFact accuracy & 55.86 & 57.42 & 58.20 & \textbf{58.40} & 57.81 & 56.64 & 57.81 & 98.6 & 99.3 \\
WikiSQL exact match & 3.71 & \textbf{28.32} & 11.13 & 22.07 & 7.42 & 26.76 & 8.79 & 94.5 & 78.9 \\
WikiSQL execution & 4.69 & \textbf{38.28} & 15.04 & 29.88 & 10.55 & 36.33 & 11.72 & 94.9 & 77.9 \\
HiTab exact match & 19.73 & \textbf{23.83} & 22.85 & 23.44 & 23.24 & 23.24 & \textbf{23.83} & 97.5 & 104.3 \\
FinQA numeric accuracy & 1.17 & 1.37 & 1.37 & \textbf{1.56} & 1.37 & \textbf{1.56} & 1.37 & 114.3 & 100.0 \\
\addlinespace
\textit{Llama 3.2 1B, seed 42} & \textit{0} & \multicolumn{2}{c}{\textit{0.0119}} & \multicolumn{2}{c}{\textit{0.0040}} & \multicolumn{2}{c}{\textit{0.0040}} & & \\
TabFact accuracy & 50.39 & 51.76 & 51.17 & \textbf{53.12} & 49.41 & \textbf{53.12} & 49.02 & 102.6 & 95.8 \\
WikiSQL exact match & 33.98 & \textbf{45.90} & 32.03 & 42.38 & 30.27 & 42.97 & 30.08 & 93.6 & 93.9 \\
WikiSQL execution & 44.73 & \textbf{58.40} & 42.97 & 56.25 & 39.84 & 57.03 & 40.23 & 97.7 & 93.6 \\
HiTab exact match & 18.55 & \textbf{25.59} & 22.07 & 23.83 & 22.07 & 24.41 & 23.24 & 95.4 & 105.3 \\
FinQA numeric accuracy & 0.78 & \textbf{1.56} & 1.37 & 1.37 & 1.37 & \textbf{1.56} & 1.17 & 100.0 & 85.7 \\
\bottomrule
\end{tabular}
\caption{Scores (\%) on 512 matched items per benchmark. Italic rows give trainable shares per adapter (\% of base). Separate fits one adapter per task. Shared fits one across all tasks. Ratios use unrounded scores in each regime.}
\label{tab:multitask}
\end{table*}

\paragraph{Qwen3-0.6B.} Sharing reduces WikiSQL exact match for all three methods at both seeds. For SDVD the score falls from 27.73\% to 8.79\% at seed 42 and from 26.76\% to 8.79\% at seed 43. Execution accuracy falls from 37.50\% to 11.91\% and from 36.33\% to 11.72\%. Shared \ia{} leads shared SDVD and QDR on both WikiSQL measures at both seeds. Across the two Qwen3-0.6B seeds, the largest changes between regimes are 1.17 points for TabFact and 0.98 for HiTab. FinQA scores stay below 2\%. The shared SDVD checkpoint uses 86,016 trainable values, compared with 143,360 for shared \ia{} and 344,064 across the four separate SDVD checkpoints.

\paragraph{Llama 3.2 1B.} SDVD's WikiSQL exact match drops from 42.97\% with a separate adapter to 30.08\% with a shared adapter. The paired 95\% item-bootstrap interval for the change is $-16.41$ to $-9.57$ percentage points. Execution accuracy drops from 57.03\% to 40.23\%. All three shared adapters score below the frozen base on both WikiSQL metrics in this run. Shared SDVD leads on HiTab among the shared adapters, with 23.24\% exact match compared with 22.07\% for shared \ia{} and QDR. It trains 49,152 values, one third of shared \ia{}'s count.

\paragraph{Training cost.} On Qwen3-0.6B at seed 42, SDVD's shared training loop takes 44.70 seconds and the sum of the four separate loops is 44.90 seconds. The Llama 3.2 1B loops take 46.24 and 46.53 seconds, respectively. The full comparisons take 23 min 34 s on Qwen and 10 min 1 s on Llama, including setup and evaluation. This measures sharing under a fixed per-task example budget and one common optimizer recipe.

\subsubsection{Low-rank LoRA on the same mixture}
\label{sec:loramix}
We repeat the shared and separate regimes with ordinary LoRA at ranks 1 and 4 and with a fixed-A rank-1 control. These runs use the same examples, optimizer, projections, and prompts. Ordinary LoRA trains both factors with \(\alpha/r=1\). Fixed-A LoRA uses the equal-budget control from Section~\ref{sec:followup} and saves the frozen input factor for reloading.

On Qwen3-0.6B, fixed-A, rank-1, and rank-4 LoRA train 86,016, 229,376, and 917,504 values respectively. On Llama 3.2 1B, they train 49,152, 245,760, and 983,040. Supplementary Table~S5 reports both regimes on all benchmarks and the shared \ia{} and SDVD comparisons. The repeated frozen generations match the original runs.

\paragraph{Qwen3-0.6B.} On WikiSQL, shared rank-1 LoRA scores 27.93--28.91\% exact match and 38.48--40.04\% execution accuracy across the two seeds. Shared rank-4 LoRA raises these ranges to 40.04--40.43\% and 57.03--57.62\%. For comparison, shared \ia{} scores 11.13--11.72\% exact match, and shared SDVD scores 8.79\% on both seeds. The separate rank-4 adapters reach 48.63\% exact match on both seeds. At SDVD's budget of 86,016 trainable values, shared fixed-A LoRA reaches 7.62--8.20\% exact match and 10.74--11.33\% execution accuracy. Shared rank-4 TabFact accuracy lies below the frozen score at both seeds, and HiTab rankings change with the seed.

\paragraph{Llama 3.2 1B.} Shared rank-4 LoRA reaches 49.41\% WikiSQL exact match and 61.52\% execution accuracy. The separate rank-4 checkpoint reaches 65.04\% and 75.59\%, respectively. Shared rank-1 LoRA reaches 43.75\% and 55.47\%, with 245,760 trainable values. Shared fixed-A LoRA reaches 31.64\% and 41.60\%, compared with 30.08\% and 40.23\% for equally sized SDVD. SDVD leads the shared HiTab comparisons at 23.24\%, compared with 22.46\% for rank-4 LoRA and 20.12\% for fixed-A LoRA.

\paragraph{Sharing and rank.} From rank 1 to 4, shared WikiSQL scores rise on both backbones. The exact-match gap between shared and separate adapters narrows on Qwen3-0.6B and widens on Llama 3.2 1B. The shared rank-4 training loops take 40.32 seconds on Qwen and 43.93 seconds on Llama at seed 42. The current fixed-A checkpoints store 934,352 and 992,688 bytes, respectively, including the frozen factor. The corresponding SDVD checkpoints store 352,184 and 201,256 bytes.

\section{Parameter budget and running time}
In the original four-backbone grid, SDVD trains under 0.015\% of the base parameter count and uses one third to three fifths as many trainable values as \ia{} (Table~\ref{tab:sdvd-setup}). Each task checkpoint stores the scale vectors, which occupy 192 to 560 KiB as raw float32 values. The frozen bases occupy 144 to 616 MiB at runtime, matching QDR for each model. SDVD basis setup takes 3.96 to 22.78 seconds, compared with 0.36 to 1.07 for QDR.

\begin{table}[ht]
\centering\small
\setlength{\tabcolsep}{1.5pt}
\begin{tabular}{@{}lrrrrrr@{}}
\toprule
 & \multicolumn{2}{c}{SDVD/QDR} & \multicolumn{2}{c}{\ia{}} & \multicolumn{2}{c}{Setup (s)} \\
\cmidrule(lr){2-3}\cmidrule(lr){4-5}\cmidrule(lr){6-7}
Backbone & Count & \% & Count & \% & QDR & SDVD \\
\midrule
Qwen3-1.7B & 114,688 & 0.0067 & 229,376 & 0.0133 & 0.70 & 9.73 \\
Qwen3-0.6B & 86,016 & 0.0144 & 143,360 & 0.0241 & 0.50 & 3.96 \\
Llama 3.2 1B & 49,152 & 0.0040 & 147,456 & 0.0119 & 0.36 & 5.26 \\
Llama 3.2 3B & 143,360 & 0.0045 & 286,720 & 0.0089 & 1.07 & 22.78 \\
\bottomrule
\end{tabular}
\caption{Trainable counts and shares (\% of the frozen base) per adapter, with basis setup seconds per model load on the RTX 3080 Ti.}
\label{tab:sdvd-setup}
\end{table}

On Llama 3.2 3B WikiSQL, the training loop takes 139.7 seconds with SDVD, 137.4 with QDR, and 115.6 with \ia{}. SDVD and QDR use the same loop operations and have similar training times across the four backbones (Supplementary Sections~S1 and~S6).

On Qwen3-8B \mbox{WikiSQL}, SDVD takes 30.07 seconds for setup and 163.13 for training, compared with 1.25 and 163.67 for QDR. Reusing the basis across tasks amortizes setup on the same backbone. Supplementary Table~S4 reports evaluation time and peak allocated memory.

\section{Discussion}
\paragraph{When does the singular basis help?}
Qwen3-0.6B \mbox{WikiSQL} shows the clearest effect of basis choice among matched-budget adapters (Table~\ref{tab:fresh-main}). The smaller gap with more training data and steps, and the near tie with native output scaling on Llama 3.2 3B, show how this effect varies with the recipe and backbone.

\paragraph{What changes in the generated answers?}
The WikiSQL execution and SQuAD span analyses both show that the scoring protocol affects measured gains. For WikiSQL, the execution gain over QDR is concentrated on items for which only one output runs under the restricted parser. For SQuAD, much of the exact-match gain coincides with extracting a reference span already present in the base response. On the forced-choice tasks, where the output choices fix the answer format, differences are small and the base leads on ARC-Challenge.

\paragraph{One adapter across tasks.}
A shared SDVD adapter stores a quarter of the scales needed for four task-specific adapters. With one shared adapter, SDVD reaches 95.8--99.3\% of \ia{}'s TabFact accuracy and 99.2--105.3\% of its HiTab exact match across the runs (Table~\ref{tab:multitask}). It retains 75.0--78.9\% of \ia{}'s \mbox{WikiSQL} exact match on Qwen3-0.6B and 93.9\% on Llama 3.2 1B. In that Llama run, both shared adapters score below the frozen base on \mbox{WikiSQL} exact match. The shared SDVD adapter trains three fifths as many parameters as \ia{} on Qwen3-0.6B and one third as many on Llama 3.2 1B.

\paragraph{Accuracy at a smaller budget.}
On Llama 3.2 1B, one answer separates SDVD and rank-four LoRA on task-specific TabFact, and four answers separate them on shared HiTab (Table~\ref{tab:paired-lora-4}). Both paired intervals include zero. Testing equivalence within a specified accuracy margin would require enough held-out items to resolve that margin.

\section{Conclusion}
\label{sec:conclusion}
SDVD adapts each frozen projection by learning one scale per singular value. The centered formulation preserves the pretrained function at initialization and provides a merge rule for deployment. Each task checkpoint stores a single scale vector per adapted projection. Across Qwen3 and Llama backbones up to 8B, SDVD trains fewer than \(0.015\%\) of the base parameters.

SDVD achieves similar observed scores to rank-four LoRA for task-specific TabFact and shared HiTab on Llama 3.2 1B with \(95\%\) fewer trainable parameters. On Qwen3-0.6B \mbox{WikiSQL}, it improves exact match over three equal-budget controls across three seeds and ties \ia{} in the larger-data run with \(40\%\) fewer trainable parameters. Larger adapters lead on several \mbox{WikiSQL} comparisons.
\label{main-content-end}

\clearpage
\section*{Limitations}
Most comparisons use one training seed and a common learning rate. The WikiSQL seed repeats reuse the same test items, and the bootstrap intervals quantify test-item variation conditional on the fitted checkpoints. Answer formatting, generation limits, and the restricted SQL parser affect measured scores. Comparisons with additive singular-value tuning under the same optimizer would help isolate the effect of multiplicative scaling. Runtime measurements apply to unmerged adapters.

\bibliography{qdr}

\appendix
\section{Reproduction}
\label{app:reproduction}
\begingroup
\captionsetup{hypcap=false}
\noindent\begin{minipage}{\columnwidth}
\centering\small
\setlength{\tabcolsep}{3pt}
\begin{tabularx}{\linewidth}{@{}l>{\raggedright\arraybackslash}X@{}}
\toprule
Setting & Configuration \\
\midrule
Optimizer & AdamW \\
Peak learning rate & \(2\times10^{-4}\) \\
Schedule & Cosine decay, 5\% warmup \\
Weight decay & 0.01 \\
Gradient clipping & Norm 1 \\
Input limits & 512 tokens for each training sequence or generation prompt \\
Supervised tokens & Answer and end-of-sequence, with the native chat template \\
Target projections & Key, value, feed-forward down \\
\bottomrule
\end{tabularx}
\captionof{table}{Shared training settings. Warmup is rounded to the nearest optimizer step.}
\label{tab:repro-optimizer}
\end{minipage}

\par\medskip
\noindent\begin{minipage}{\columnwidth}
\centering\small
\setlength{\tabcolsep}{2.5pt}
\begin{tabular}{@{}lrrrr@{}}
\toprule
Run & Train & Eval. & Steps & Seeds \\
\midrule
Initial grid and non-MMLU & 512 & 200 & 64 & 42 \\
MMLU Elem.\ Math & 46 & 200 & 60 & 42 \\
Fresh Qwen3-0.6B & 512 & 1,024 & 64 & 42--44 \\
Fresh Llama 3.2 3B & 512 & 1,024 & 64 & 42 \\
Fresh Qwen3-8B & 1,024 & 1,024 & 64 & 42 \\
WikiSQL extension & 2,048 & 1,024 & 256 & 42 \\
Mixture Qwen3-0.6B & 512 & 512 & 64 & 42, 43 \\
Mixture Llama 3.2 1B & 512 & 512 & 64 & 42 \\
\bottomrule
\end{tabular}
\captionof{table}{Examples per task, updates per adapter, and training seeds. Mixture rows cover shared and task-specific fits.}
\label{tab:repro-samples}

\raggedright
The initial Qwen3-0.6B TabFact and \mbox{WikiSQL} fits also use seeds 43 and 44. MMLU trains for ten epochs. Evaluation seeds are 20260721 (initial and capability) and 20261124 (fresh and mixture).
\end{minipage}

\par\medskip
\noindent\begin{minipage}{\columnwidth}
\centering\small
\setlength{\tabcolsep}{2.5pt}
\begin{tabular}{@{}lrrr@{}}
\toprule
Run & Microbatch & Accum. & Eval. \\
\midrule
Initial Llama 3.2 3B & 1 & 8 & 8 \\
Initial and capability, other & 2 & 4 & 32 \\
Thinking Mode, 200 items & -- & -- & 40 \\
Fresh Qwen3-0.6B & 8 & 1 & 256 \\
Fresh Llama 3.2 3B & 8 & 1 & 96 \\
Fresh Qwen3-8B & 8 & 2 & 160 \\
Mixture Qwen3-0.6B & 8 & 1 & 256 \\
Mixture Llama 3.2 1B & 8 & 1 & 192 \\
\bottomrule
\end{tabular}
\captionof{table}{Training microbatch size, gradient accumulation, and evaluation batch size. The initial Llama 3.2 3B runs use gradient checkpointing.}
\label{tab:repro-batches}

\raggedright
Mixture microbatches are per task. Shared updates average the four token-normalized task losses.
\end{minipage}

\par\medskip
\noindent\begin{minipage}{\columnwidth}
\centering\small
\setlength{\tabcolsep}{3pt}
\begin{tabularx}{\linewidth}{@{}l>{\raggedright\arraybackslash}X@{}}
\toprule
Setting & Configuration \\
\midrule
SDVD and QDR & Unit-initialized float32 scales. Frozen bfloat16 weights and bases. \\
Spectral bands & One quarter of singular values \\
LoRA & \(r\in\{1,2,4,16\}\), \(\alpha/r=1\). Kaiming-uniform \(A\), zero \(B\). Fresh and mixture initialization seed 42. \\
Greedy generation & 12 new tokens for TabFact, 64 for \mbox{WikiSQL}, 48 each for HiTab and FinQA \\
GSM8K & 32 tokens in concise mode, 1,000 in Thinking Mode \\
Scoring & Summed label-token log likelihood for forced choice. SQuAD matches case-folded word tokens, retaining articles. Thinking Mode requires a closing \texttt{</think>} tag. \\
Assistant prefix & \texttt{Answer:} for training and concise evaluation \\
Hardware & RTX 3080 Ti for initial and capability fits. 48~GiB vGPU for fresh and mixture fits. \\
\bottomrule
\end{tabularx}
\captionof{table}{Adapter, decoding, and hardware settings. Each fit uses one GPU.}
\label{tab:repro-other}
\end{minipage}

\par\medskip
\noindent\begin{minipage}{\columnwidth}
\centering\small
\setlength{\tabcolsep}{3pt}
\begin{tabularx}{\linewidth}{@{}l>{\raggedright\arraybackslash}X@{}}
\toprule
Task & User instruction \\
\midrule
TabFact & Verify the statement using the table. Reply with entailed or refuted. \\
WikiSQL & Write only the SQL query that answers the question. Use table as the table name. \\
HiTab & Answer the question using the table. Return only the short answer. \\
FinQA & Answer the question using the financial report. Return only the final number. \\
MMLU, ARC & Answer the question. Return only the option letter. \\
SQuAD & Copy the short answer from the passage. \\
MultiNLI & Classify the inference as entailment, neutral, or contradiction. Return only the label. \\
GSM8K (32) & Solve the problem. Return only the final number. \\
GSM8K (1,000) & End your response with Answer: followed by the final number. \\
\bottomrule
\end{tabularx}
\captionof{table}{User instructions for the main comparisons. Long context is truncated while keeping the instruction and question.}
\label{tab:repro-prompts}
\end{minipage}
\endgroup

\clearpage
\section{Supporting SDVD comparisons}
\label{app:sdvd-support}
Differences report SDVD minus the comparator. The 95\% paired item-bootstrap intervals use 10,000 resamples and condition on the fitted checkpoints.

\subsection{WikiSQL at matched trainable budgets}
Each method trains 86,016 parameters on Qwen3-0.6B. Table~\ref{tab:paired-wikisql-em} reports paired exact-match differences on the same 1,024 held-out questions for each seed.

\begingroup
\captionsetup{hypcap=false}
\par\smallskip
\noindent\begin{minipage}{\columnwidth}
\centering\small
\setlength{\tabcolsep}{4pt}
\begin{tabular}{@{}lrrc@{}}
\toprule
Comparator & Seed & Diff. (pp) & 95\% interval \\
\midrule
QDR & 42 & \(+4.20\) & \([2.93,5.57]\) \\
 & 43 & \(+3.61\) & \([2.34,4.98]\) \\
 & 44 & \(+3.52\) & \([2.34,4.79]\) \\
\addlinespace
Output scaling & 42 & \(+2.93\) & \([1.76,4.20]\) \\
 & 43 & \(+2.15\) & \([1.07,3.22]\) \\
 & 44 & \(+2.05\) & \([0.98,3.12]\) \\
\addlinespace
Fixed-A LoRA-1 & 42 & \(+5.86\) & \([4.39,7.42]\) \\
 & 43 & \(+5.96\) & \([4.39,7.52]\) \\
 & 44 & \(+4.59\) & \([3.22,6.05]\) \\
\bottomrule
\end{tabular}
\captionof{table}{Paired WikiSQL exact-match differences in percentage points (pp). Output scaling rescales native coordinates. Fixed-A LoRA-1 trains its output factor.}
\label{tab:paired-wikisql-em}
\end{minipage}

\newpage
\subsection{WikiSQL execution}
The comparison against QDR below uses the same questions and the restricted execution parser. The net gain comes almost entirely from items where only one output executes.

\par\smallskip
\noindent\begin{minipage}{\columnwidth}
\centering\small
\setlength{\tabcolsep}{3pt}
\begin{tabular}{@{}lrrr@{}}
\toprule
 & & \multicolumn{2}{c}{Net correct answers} \\
\cmidrule(lr){3-4}
Seed & Both executed & Overall & Among both \\
\midrule
42 & 451 & \(+52\) & \(-1\) \\
43 & 441 & \(+53\) & \(+2\) \\
44 & 444 & \(+44\) & \(-2\) \\
\bottomrule
\end{tabular}
\captionof{table}{SDVD versus QDR on Qwen3-0.6B WikiSQL. Both executed counts items where both outputs execute. Net counts subtract correct QDR answers from correct SDVD answers.}
\label{tab:paired-wikisql-exec}
\end{minipage}

\subsection{Rank-four LoRA on Llama 3.2 1B}
SDVD uses 49,152 trainable parameters versus 983,040 for rank-four LoRA, a 95\% reduction. The intervals for the observed score differences both include zero.

\par\smallskip
\noindent\begin{minipage}{\columnwidth}
\centering\small
\setlength{\tabcolsep}{3pt}
\begin{tabular}{@{}lrrrc@{}}
\toprule
Task & SDVD & LoRA-4 & Diff. (pp) & 95\% interval \\
\midrule
TabFact & 105/200 & \textbf{106/200} & \(-0.50\) & \([-7.00,6.50]\) \\
HiTab & \textbf{119/512} & 115/512 & \(+0.78\) & \([-2.34,3.91]\) \\
\bottomrule
\end{tabular}
\captionof{table}{Correct answers out of the matched test items. TabFact uses task-specific adapters. HiTab uses shared multi-task adapters.}
\label{tab:paired-lora-4}
\end{minipage}
\endgroup

\end{document}